\pdfoutput=1
\documentclass[journal,twoside,web]{ieeecolor}

\usepackage{tmi}
\makeatletter
\def\ps@titlepagestyle{%
  \def\@oddfoot{}\def\@evenfoot{}%
  \def\@oddhead{\begin{tabular}{@{}p{43pc}@{}}\\[-24pt]\vbox{\hsize43pc\scriptsize\textsf\leftmark \hfill \textsf\thepage\hbox{}}\\[-19pt]%
        \vbox{\color{subsectioncolor}\hrule height1pt width43pc depth0pt}\end{tabular}}%
  \def\@evenhead{\begin{tabular}{@{}p{43pc}@{}}\\[-24pt]\vbox{\hsize43pc\scriptsize\textsf\thepage \hfill \textsf\leftmark\hbox{}}\\[-19pt]%
        \vbox{\color{subsectioncolor}\hrule height1pt width43pc depth0pt}\end{tabular}}%
}
\makeatother
\usepackage[nocompress]{cite}
\usepackage{amsmath,amssymb,amsfonts}
\usepackage{algorithm}
\usepackage{algorithmic}
\usepackage{graphicx}
\usepackage{tikz}
\usepackage{etoolbox}
\makeatletter
\patchcmd{\@makecaption}{\setbox\@tempboxa\hbox}{\sbox\@tempboxa}{}{\PackageError{Oral3R}{Caption color patch 1 failed}{}}
\patchcmd{\@makecaption}{\setbox\@tempboxa\hbox}{\sbox\@tempboxa}{}{\PackageError{Oral3R}{Caption color patch 2 failed}{}}
\patchcmd{\@makecaption}{\normalcolor~~\sf}{\normalcolor\kern0.6em\sf}{}{\PackageError{Oral3R}{Caption spacing patch 1 failed}{}}
\patchcmd{\@makecaption}{\normalcolor~~ }{\normalcolor\kern0.6em}{}{\PackageError{Oral3R}{Caption spacing patch 2 failed}{}}
\makeatother
\usepackage{textcomp}
\usepackage{booktabs}
\usepackage{bm}
\usepackage{microtype}
\makeatletter
\let\NAT@parse\undefined
\makeatother
\usepackage{hyperref}
\usepackage{xurl}
\usepackage[capitalise]{cleveref}
\crefname{section}{Sec.}{Secs.}
\Crefname{section}{Sec.}{Secs.}
\crefname{subsection}{Sec.}{Secs.}
\Crefname{subsection}{Sec.}{Secs.}
\crefname{subsubsection}{Sec.}{Secs.}
\Crefname{subsubsection}{Sec.}{Secs.}
\crefname{figure}{Fig.}{Figs.}
\Crefname{figure}{Fig.}{Figs.}
\crefname{table}{Table}{Tables}
\Crefname{table}{Table}{Tables}

\hypersetup{
  colorlinks=true,
  linkcolor=subsectioncolor,
  citecolor=subsectioncolor,
  urlcolor=subsectioncolor,
  pdftitle={Oral3R: Feed-Forward 3D Dental Surface Reconstruction From Five Intra-Oral Photos},
  pdfauthor={Weizhen Wang, Zhentao Liu, Chenfan Xu, and Zhiming Cui},
  pdfsubject={Preprint},
  pdfkeywords={Intra-oral photography, dental surface reconstruction, multi-view 3D reconstruction, dual-domain learning}
}
\newcommand{\metricstat}[2]{\ensuremath{#1\mathord{\pm}#2}}
\def\BibTeX{{\rm B\kern-.05em{\sc i\kern-.025em b}\kern-.08em
    T\kern-.1667em\lower.7ex\hbox{E}\kern-.125emX}}

\begin{document}

\bstctlcite{TMIReferenceControl}

\title{Oral3R: Feed-Forward 3D Dental Surface Reconstruction From Five Intra-Oral Photos}

\author{Weizhen Wang, Zhentao Liu, Chenfan Xu, and Zhiming Cui
\thanks{Weizhen Wang, Zhentao Liu, Chenfan Xu, and Zhiming Cui are with the School of Biomedical Engineering \& State Key Laboratory of Advanced Medical Materials and Devices, ShanghaiTech University, Shanghai, 201210, China (e-mail: \{wangwzh2025, liuzht2022, xuchf2023, cuizhm\}@shanghaitech.edu.cn).}
\thanks{Corresponding author: Zhiming Cui.}}

\maketitle

\begin{abstract}
Routine five-view intra-oral photographs document dental anatomy during orthodontic treatment but lack 3D surface geometry for assessing spatial relationships and morphological changes.
Recovering 3D surfaces of both dental arches and adjacent gingiva remains challenging due to sparse and uncalibrated views, weak enamel texture, and specular reflections.
Existing methods either rely on predefined shape statistics that may constrain patient-specific geometric detail, or generative priors that would introduce anatomically unfaithful geometry.
We present Oral3R, the first feed-forward framework for joint reconstruction of both dental arches and adjacent gingiva from five intra-oral photographs without camera parameters or test-time geometric optimization.
To recover both coherent arch geometry and fine crown morphology, its hierarchical architecture combines multi-view point-map global prediction with local occlusal enhancement.
We train our model on both synthetic renderings from intra-oral scans (IOS) and real clinical photographs paired with IOS.
Progressive dual-domain geometry learning sequentially trains the global prediction and local enhancement networks, advancing each from pixel-aligned synthetic supervision to mixed-domain adaptation.
On real data, Oral3R achieves Chamfer distances of 0.350~mm for tooth surfaces and 0.618~mm for complete dental surfaces, outperforming competing methods.
\end{abstract}


\section{Introduction}
\label{sec:introduction}

\IEEEPARstart{O}{rthodontic} assessment and longitudinal monitoring rely on accurate records of tooth alignment, dental arch morphology, and inter-arch relationships, commonly documented through intra-oral scans (IOS) and routine intra-oral photography \cite{rischen2013records}.
While IOS directly capture detailed 3D crown and gingival surfaces for quantitative evaluation~\cite{alassiry2023clinical,grunheid2014scanner}, their reliance on dedicated scanners and in-person visits limits frequent or remote assessments~\cite{mangano2017scanners}.
In contrast, routine five-view intra-oral photographs (frontal, bilateral buccal, and maxillary and mandibular occlusal views) are widely acquired throughout treatment using more accessible equipment~\cite{sandler2012photographs,aboPhotographRequirements}.
Although lacking explicit 3D geometry, these complementary photographs provide valuable visual cues about underlying dental morphology and spatial arrangement~\cite{jackson2019diagnostic}.
Reconstructing patient-specific 3D surfaces of both dental arches and adjacent gingiva from such photographs could facilitate quantitative longitudinal assessment and remote orthodontic monitoring~\cite{moylan2019monitoring,sangalli2024monitoring}.
However, such reconstruction poses two major challenges.
First, limited cross-view overlap and unknown camera parameters hinder reliable correspondence matching and geometric alignment, making it difficult to recover coherent tooth arrangements and inter-arch relationships.
Second, partial visibility, specular reflections, and weak enamel texture constrain the faithful reconstruction of gingival contours and fine-grained crown structures.

Previous studies have sought to address these challenges using predefined shape statistics and generative models.
Methods based on statistical shape priors \cite{chen2024automatic,wang2025high} fit parametric tooth models to photographic observations, providing structural constraints on tooth arrangement and arch geometry.
However, their predefined shape spaces may restrict the recovery of patient-specific variations in crown morphology.
Generative models synthesize additional views for subsequent surface reconstruction \cite{xu2024teethdreamer} or leverage learned priors to recover dental geometry \cite{deng2026archnet,liao2026highfidelity}, alleviating the sparsity of input observations.
Nevertheless, generated views or geometries may deviate from patient-specific anatomy due to insufficient geometric constraints, affecting both local tooth morphology and global arch relationships.

Recent feed-forward geometric foundation models, such as VGGT \cite{wang2025vggt} and Depth Anything 3 (DA3) \cite{lin2026da3}, predict dense, image-aligned geometry such as depth or point maps across multiple views, offering a promising solution for reconstructing dental structures from sparse photographs.
However, because these models are trained primarily on natural scenes, they do not generalize directly to intra-oral imagery with its distinctive appearance and fine dental anatomy, highlighting the need for domain-specific adaptation.

We propose Oral3R, a feed-forward framework for reconstructing the 3D surfaces of both dental arches and adjacent gingiva from five routine intra-oral photographs.
We develop a hierarchical reconstruction architecture comprising a global structure prediction network and a local occlusal enhancement network.
Built upon a pretrained VGGT backbone, the global prediction network integrates multi-view geometric and anatomical information to recover coherent dental arch structures.
Because occlusal photographs capture crown morphology more directly than other views, the local enhancement network focuses on them to refine patient-specific crown details.
The resulting five-view point maps are then merged into a unified point cloud and converted into continuous 3D surface meshes via Poisson surface reconstruction~\cite{kazhdan2013screened}.
To train this architecture effectively, we curate a dual-domain dataset comprising IOS-rendered synthetic images and real clinical photographs paired with IOS.
The synthetic renderings provide precise pixel-wise geometric supervision, whereas the clinical pairs adapt the model to real intra-oral data.
Building on this dataset, we introduce progressive dual-domain geometry learning to sequentially train the global and local networks, advancing each from synthetic supervision to mixed-domain adaptation.
Furthermore, we develop prediction-adaptive anatomical surface correspondence (PA-ASC) to enable geometric supervision from paired clinical photographs and IOS surfaces without known dense correspondences.

Our main contributions are summarized as follows:

\begin{enumerate}
    \item \textbf{Feed-forward dental surface reconstruction.} We present Oral3R, which directly reconstructs both dental arches and adjacent gingiva from five routine intra-oral photographs without known camera parameters or patient-specific optimization.
    \item \textbf{Hierarchical dental geometry reconstruction.} We develop a global structure prediction network for coherent dental arch reconstruction and a local occlusal enhancement network to improve patient-specific crown morphology.
    \item \textbf{Progressive dual-domain geometry learning.} We introduce a progressive training strategy that combines complementary geometric supervision from synthetic and real data, together with PA-ASC to establish geometric correspondences between predicted point maps and clinical IOS surfaces.
\end{enumerate}

\section{Related Work}
\label{sec:related_work}

\subsection{Dental Reconstruction from Intra-oral Photographs}
\label{subsec:dental_recon}

Methods based on shape statistics reconstruct 3D dental geometry by fitting parametric tooth models to photographic observations, providing a structured basis for recovering tooth arrangement and arch geometry. Wirtz et al.~\cite{wirtz2021automatic} reconstructed dental arches by fitting a coupled statistical shape model of tooth morphology and spatial arrangement to contours extracted from five intra-oral photographs. Building on this approach, Chen et al.~\cite{chen2024automatic} separately parameterized tooth shape and pose, enabling alternating optimization of the corresponding model parameters. Wang et al.~\cite{wang2025high} further incorporated monocular depth estimates and image luminance to improve tooth surface reconstruction beyond contour-based fitting.
However, their predefined shape spaces may limit the reconstruction of patient-specific crown morphology, and obtaining the geometric details requires patient-specific optimization.

Generative methods typically leverage diffusion priors to infer missing visual or geometric information for 3D dental reconstruction.
TeethDreamer \cite{xu2024teethdreamer} employs diffusion-based view synthesis to alleviate limited cross-view overlap, using the generated RGB images and normal maps for neural surface reconstruction.
ARCH-Net~\cite{deng2026archnet} instead infers 3D tooth geometry from multi-view contours via conditional latent diffusion, then fits statistical shape models for high-resolution mesh reconstruction.
DenGaussDiff \cite{liao2026highfidelity} incorporates diffusion-generated depth and normal information into Gaussian neural-field optimization to improve dental crown reconstruction.
However, the input photographs may not sufficiently constrain whether the generated views or inferred geometries preserve the patient's tooth arrangement and inter-arch relationship.
Deviations in these structures can propagate into errors in the reconstructed arch geometry and occlusion.

\subsection{Feed-Forward Geometric Foundation Models}
\label{subsec:feed_forward_3d_reconstruction}

Recent feed-forward geometric foundation models directly infer dense 3D representations from input images, offering an alternative to patient-specific model fitting and optimization-based reconstruction.
VGGT \cite{wang2025vggt} employs alternating frame-wise and global self-attention to jointly predict camera parameters and dense point maps from multi-view images.
DA3 \cite{lin2026da3} adopts a unified depth--ray representation and teacher--student learning to recover spatially consistent geometry from an arbitrary number of views.
Fin3R \cite{ren2025fin3r} further improves fine-grained geometry through monocular knowledge distillation, highlighting the limitations of existing feed-forward models under insufficient high-fidelity geometric supervision.
Despite these advances, directly applying general-purpose geometric foundation models to intra-oral imagery is hindered by the substantial domain gap from natural scenes.
Domain-specific adaptation faces two key challenges.
First, the patch-based tokenization in transformer architectures compresses images into coarse feature grids, limiting fine-grained crown reconstruction.
Second, effective fine-tuning is constrained by the scarcity of large-scale real clinical training data.
To address these limitations, we propose a hierarchical framework combining a VGGT-based global structure prediction network with a local occlusal enhancement network for detailed crown morphology, supported by a dual-domain dataset and a progressive training pipeline for clinical adaptation.

\begin{figure*}[!t]
\centering
\includegraphics[width=\textwidth]{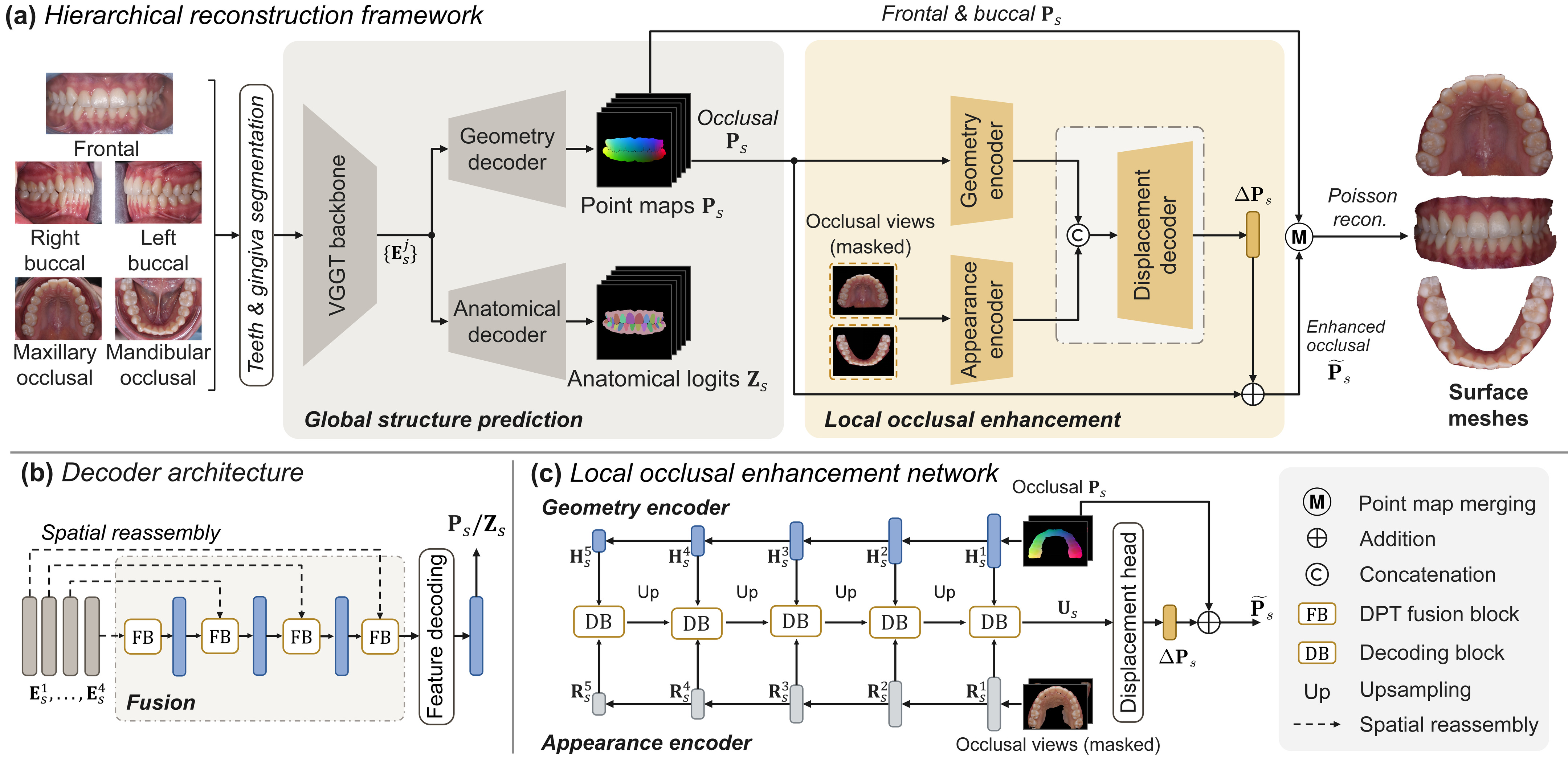}
\caption{Oral3R Overview.
(a) Five intra-oral photographs are used to reconstruct both dental arches and adjacent gingiva. 
Global prediction generates five-view point maps, followed by occlusal-view refinement via 3D displacement prediction. The refined point maps are merged for Poisson surface reconstruction.
(b) Geometry and anatomical decoders share the same DPT architecture with separate parameters.
(c) Dual appearance and geometry encoders extract multi-scale features, which are fused by a displacement decoder to predict occlusal-view 3D displacements.}
\label{fig:framework_overview}
\end{figure*}

\par\begingroup
\dimen0=\pagegoal\advance\dimen0 by -\pagetotal
\ifdim\dimen0<6\baselineskip\newpage\fi
\endgroup
\section{Method}
\label{sec:method}

\subsection{Problem Formulation and Framework Overview}
\label{subsec:problem_formulation}

Given five uncalibrated intra-oral photographs $\mathcal{I}=\{\mathbf{I}_s\}_{s=1}^{5}$, where $\mathbf{I}_s\in\mathbb{R}^{3\times H\times W}$ denotes the RGB image of view $s$, Oral3R reconstructs the 3D surfaces of both dental arches and adjacent gingiva.
The five views comprise frontal, right and left buccal, and maxillary and mandibular occlusal photographs~\cite{aboPhotographRequirements}.
As illustrated in \cref{fig:framework_overview}, the photographs are first segmented using SAM~3~\cite{carion2026sam3} to extract tooth and gingival regions and then processed by a hierarchical reconstruction architecture comprising a global prediction network and a local enhancement network.
For each view $s$, the global prediction network estimates a point map $\mathbf{P}_s\in\mathbb{R}^{3\times H\times W}$ that associates each image pixel with a 3D point in a shared coordinate frame~\cite{wang2024dust3r}.
The local enhancement network then predicts displacement maps $\Delta\mathbf{P}_s\in\mathbb{R}^{3\times H\times W}$ to enhance the two occlusal point maps.
The 3D points corresponding to foreground pixels in the resulting five point maps are merged into a unified point cloud $\mathcal{P}\subset\mathbb{R}^3$, from which surface meshes are generated using Poisson surface reconstruction~\cite{kazhdan2013screened}.

\begin{figure}[!tb]
\centering
\includegraphics[width=0.92\columnwidth]{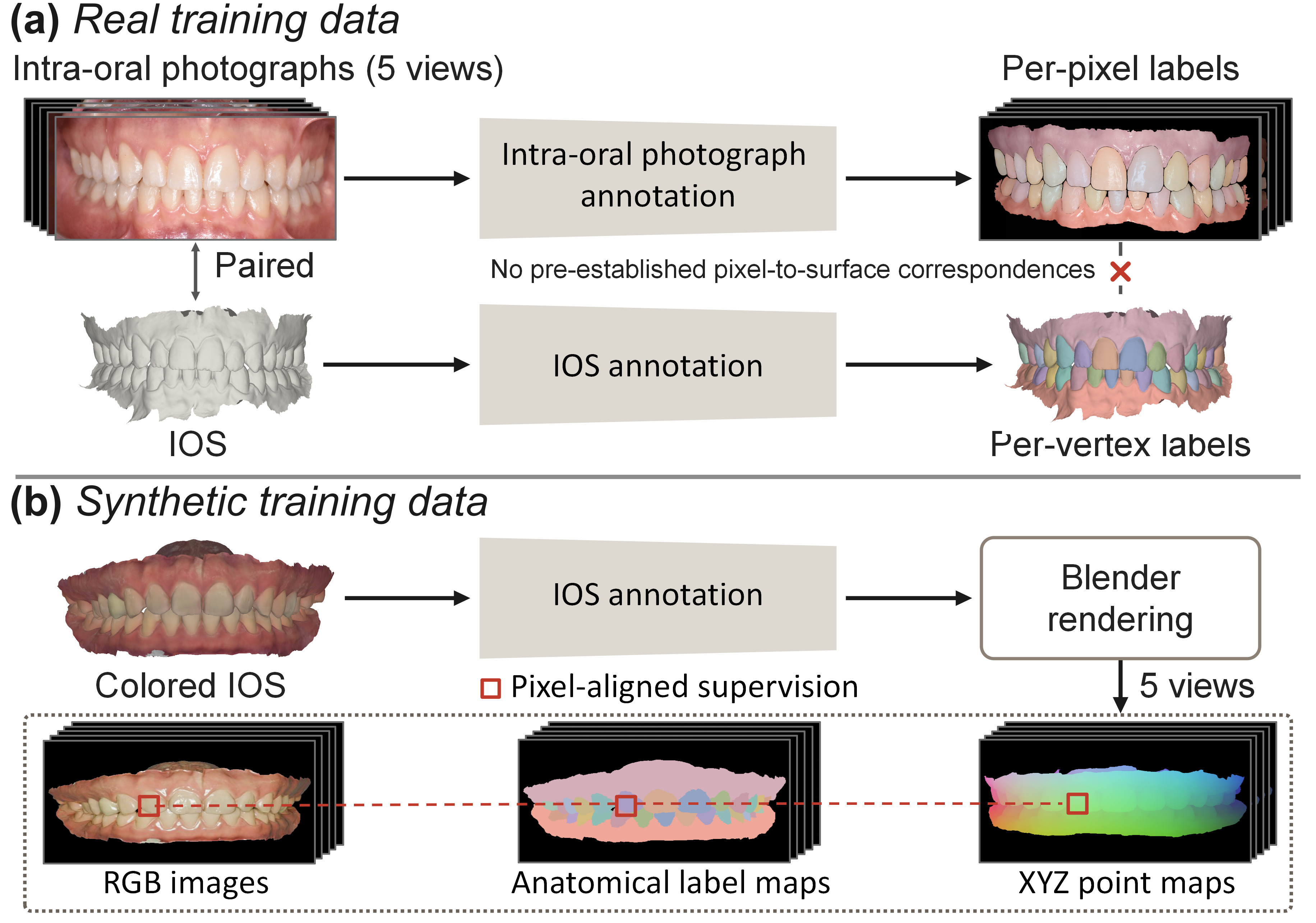}
\caption{Real and synthetic training data. (a) Paired clinical intra-oral photographs and IOS are annotated separately, without dense pixel-to-surface correspondences. (b) Colored IOS with anatomical annotations are rendered in the five intra-oral views to generate RGB images together with pixel-aligned anatomical label maps and XYZ point maps.}
\label{fig:data_supervision}
\end{figure}

To train the two networks, we develop progressive dual-domain geometry learning (\cref{subsec:training_strategy}), which combines complementary supervision from synthetic and clinical data.
As illustrated in \cref{fig:data_supervision}, synthetic renderings provide pixel-aligned 3D geometry and anatomical labels, whereas paired clinical photographs and IOS supply real intra-oral appearance and 3D surfaces. This dual-domain design enables each network to first learn dense geometric representations from synthetic data and then adapt to clinical imagery.

\subsection{Hierarchical Dental Geometry Reconstruction}
\label{subsec:vggt_reconstruction}

\subsubsection{Global Structure Prediction}

To integrate geometric information across the five views, we adopt the feature backbone of VGGT~\cite{wang2025vggt}.
Each input photograph $\mathbf{I}_s$ is first encoded into a sequence of patch tokens using DINOv2~\cite{oquab2024dinov2}.
The tokens are then processed by a stack of alternating-attention stages, each comprising a frame-wise self-attention block followed by a global self-attention block.
Frame-wise attention operates independently within each view, whereas global attention jointly processes tokens across all five views.
For subsequent dense prediction, we concatenate the patch-token features produced by the frame-wise and global attention blocks at each of four selected attention stages along the feature dimension, obtaining a multi-level representation $\mathcal{E}_s=\{\mathbf{E}_s^j\}_{j=1}^{4}$ for each view $s$.

We employ a geometry decoder to predict dense point maps in a shared 3D coordinate frame from this multi-level representation.
To help distinguish individual teeth and gingival regions, an auxiliary anatomical decoder is introduced to predict FDI tooth identities~\cite{iso3950} and separate maxillary and mandibular gingival classes.
This auxiliary classification task provides semantic supervision for global prediction.
Joint optimization of the two prediction tasks encourages the shared multi-view encoder to learn anatomically discriminative features, thereby improving geometric prediction.
As illustrated in \cref{fig:framework_overview}(b), both decoders adopt independently parameterized DPT architectures~\cite{ranftl2021dpt}.
Specifically, the geometry decoder $\mathcal{D}_{\mathrm{g}}$ and anatomical decoder $\mathcal{D}_{\mathrm{a}}$ reassemble the multi-level representations $\mathcal{E}_s$ into multi-resolution spatial feature maps, which are progressively fused and upsampled to produce the global point map $\mathbf{P}_s = \mathcal{D}_{\mathrm{g}}(\mathcal{E}_s) \in \mathbb{R}^{3\times H\times W}$ and anatomical logits $\mathbf{Z}_s = \mathcal{D}_{\mathrm{a}}(\mathcal{E}_s) \in \mathbb{R}^{K_{\mathrm{a}}\times H\times W}$, respectively, where $K_{\mathrm{a}}$ is the number of anatomical classes.

\subsubsection{Local Occlusal Enhancement}
Global prediction recovers the overall geometry of both dental arches, yet the patch-based tokenization of the ViT backbone limits spatial granularity and smooths fine-scale surface structures, particularly cusps, ridges, and occlusal fissures. Since the maxillary and mandibular occlusal photographs directly reveal these fine-grained structures, we introduce a convolutional local enhancement network for the two occlusal views, as illustrated in \cref{fig:framework_overview}(c). Operating directly on dense pixel grids, convolutional hierarchies naturally preserve local spatial details and complement the patch-based global predictor.

The enhancement network employs a symmetric dual-branch encoder spanning five spatial scales to jointly encode appearance and geometric information. For each occlusal photograph $\mathbf{I}_s$, a shared VGG-16-based CNN encoder~\cite{simonyan2015very} extracts multi-scale RGB features, forming a five-level appearance hierarchy $\mathcal{R}_s = \{\mathbf{R}_s^l\}_{l=1}^5$. In parallel, a symmetric CNN geometry encoder processes the global point map $\mathbf{P}_s$ to produce a geometric hierarchy $\mathcal{H}_s = \{\mathbf{H}_s^l\}_{l=1}^5$ with the same spatial resolutions and channel dimensions as $\mathcal{R}_s$.

In the displacement decoder, the coarsest appearance and geometric features are first fused as $\mathbf{F}_s^5 = \Phi_5([\mathbf{R}_s^5, \mathbf{H}_s^5])$, and then progressively integrated with finer-scale features from both branches through bilinear upsampling and concatenation-based skip connections:
\begin{equation}
    \mathbf{F}_s^l = \Phi_l\big([\mathrm{Up}(\mathbf{F}_s^{l+1}),\, \mathbf{R}_s^l,\, \mathbf{H}_s^l]\big), \quad l = 4, 3, 2, 1,
\end{equation}
where $[\cdot, \cdot]$ denotes channel-wise concatenation, $\mathrm{Up}(\cdot)$ denotes bilinear upsampling, and each convolutional block $\Phi_l$ comprises two $3 \times 3$ convolutional layers with group normalization and SiLU activation. The resulting full-resolution representation $\mathbf{U}_s = \mathbf{F}_s^1$ is mapped to a 3D displacement map by a convolutional displacement head $\mathcal{H}_{\mathrm{disp}}$ to refine the global point map:
\begin{equation}
\begin{aligned}
    \Delta\mathbf{P}_s &= \mathcal{H}_{\mathrm{disp}}(\mathbf{U}_s), \\
    \widetilde{\mathbf{P}}_s &= \mathbf{P}_s + \Delta\mathbf{P}_s.
\end{aligned}
\end{equation}
Here, $\widetilde{\mathbf{P}}_s, \mathbf{P}_s, \Delta\mathbf{P}_s \in \mathbb{R}^{3 \times H \times W}$ denote the enhanced point map, global point map, and predicted displacement map, respectively. The global point maps are retained for the three non-occlusal views.

\subsection{Progressive Dual-Domain Geometry Learning}
\label{subsec:training_strategy}

We develop a four-stage progressive dual-domain geometry learning strategy tailored to our hierarchical architecture.
To accommodate complex clinical appearances while retaining precise geometric supervision, each network advances from synthetic supervision to mixed-domain adaptation.
Specifically, we first train the global prediction network on synthetic data (Stage~I) and adapt it on mixed-domain data via prediction-adaptive anatomical surface correspondence (PA-ASC) (Stage~II).
With the global network frozen, we then train the local enhancement network on synthetic data (Stage~III), followed by mixed-domain adaptation using the same correspondence strategy (Stage~IV).

\subsubsection{Global Prediction Learning}
\label{subsubsec:base_geometry_learning}

\textbf{Synthetic supervision.}
To establish dental-specific geometric representations, we first train the global prediction network on synthetic renderings with pixel-aligned point maps and anatomical labels.
For a pixel $\bm{u}=(x,y)$ in view $s$, let $\bm{p}_{s,\bm{u}}=\mathbf{P}_s(\bm{u})\in\mathbb{R}^3$ and $\bm{p}_{s,\bm{u}}^{\mathrm{gt}}\in\mathbb{R}^3$ denote the corresponding 3D points in the predicted and ground-truth global point maps.
We denote the set of foreground view-pixel pairs $(s,\bm{u})$ across all five views as $\Omega$, and its subset corresponding to the two occlusal views as $\Omega_{\mathrm{occ}}\subset\Omega$.
The point-map regression loss is defined as
\begin{equation}
\mathcal{L}_{\mathrm{point}}^{\mathrm{syn}}
=
\frac{1}{|\Omega|}
\sum_{(s,\bm{u})\in\Omega}
\left\|
\bm{p}_{s,\bm{u}} - \bm{p}_{s,\bm{u}}^{\mathrm{gt}}
\right\|_2.
\label{eq:point_loss}
\end{equation}

The anatomical decoder is supervised using the corresponding pixel-level anatomical labels through a class-balanced cross-entropy loss.
Let $\Omega_k\subseteq\Omega$ denote the set of view-pixel pairs annotated as anatomical class $k$, $\pi^{k}_{s,\bm{u}}$ the softmax probability of class $k$ at pixel $\bm{u}$ in view $s$, and $w_k$ its corresponding class weight.
We further denote the set of anatomical classes with valid annotations as $\mathcal{K}_+=\{k:|\Omega_k|>0\}$.
The semantic loss is defined as
\begin{equation}
\mathcal{L}_{\mathrm{sem}}
=
-\frac{1}{\sum_{k\in\mathcal{K}_+}w_k}
\sum_{k\in\mathcal{K}_+}
\frac{w_k}{|\Omega_k|}
\sum_{(s,\bm{u})\in\Omega_k}
\log\pi^{k}_{s,\bm{u}}.
\label{eq:semantic_loss}
\end{equation}
Stage~I jointly optimizes geometric and anatomical predictions through
\begin{equation}
\mathcal{L}_{\mathrm{global}}^{\mathrm{syn}}
=
\mathcal{L}_{\mathrm{point}}^{\mathrm{syn}}
+
\lambda_{\mathrm{sem}}^{\mathrm{syn}}
\mathcal{L}_{\mathrm{sem}}.
\label{eq:synthetic_base_loss}
\end{equation}

\textbf{Mixed-domain adaptation.}
In Stage~II, we adapt the global prediction network to real intra-oral photographs using paired IOS.
Unlike synthetic data, paired clinical photographs and IOS are not pixel-aligned (\cref{fig:data_supervision}(a)), requiring spatial alignment and surface correspondence estimation to establish geometric supervision.
We therefore use PA-ASC to establish anatomy-constrained correspondences adaptive to evolving predictions.

\begin{figure}[!tb]
\centering
\includegraphics[width=0.88\columnwidth]{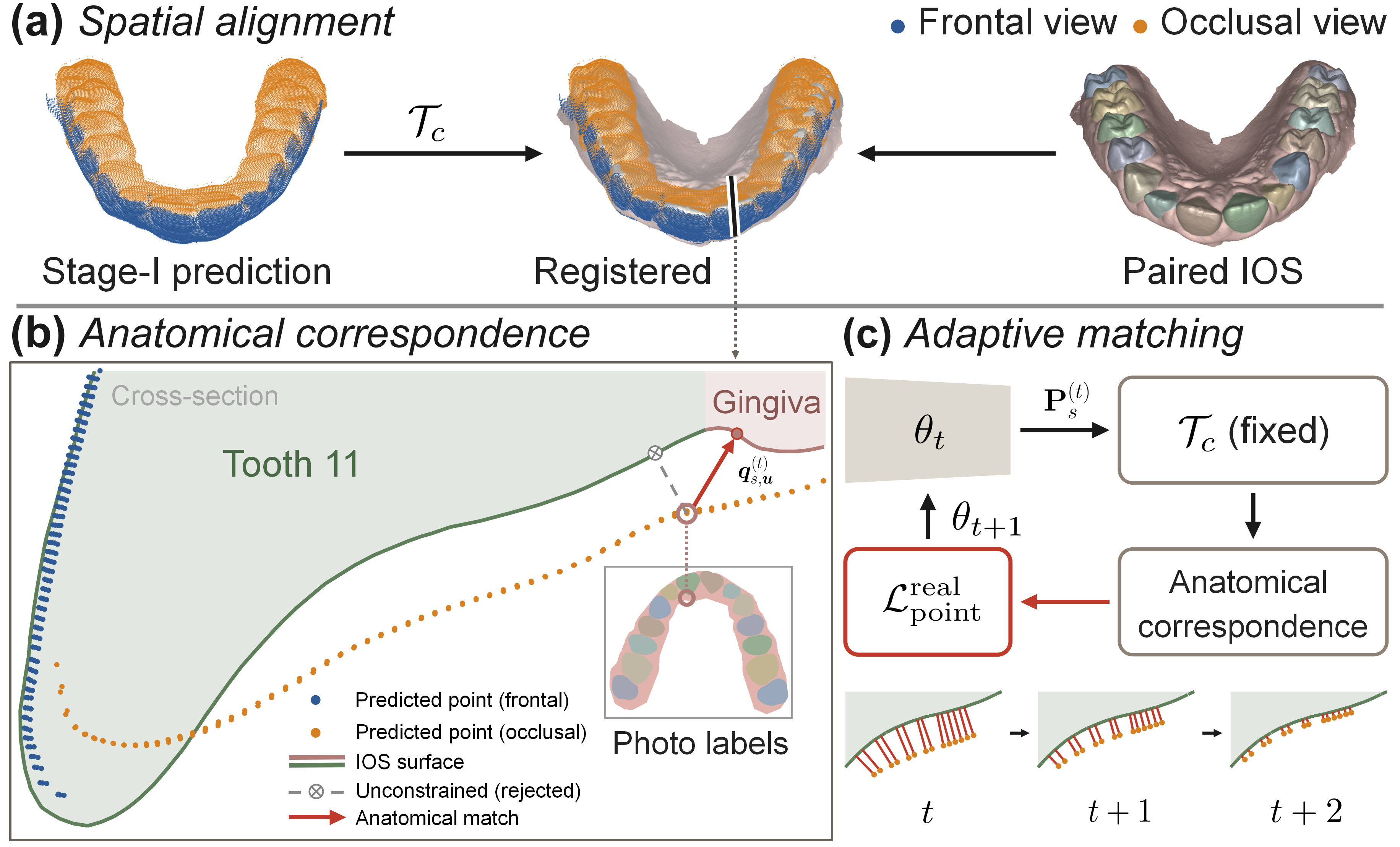}
\caption{Prediction-adaptive anatomical surface correspondence (PA-ASC) for real-data learning (illustrated with Stage II). (a) Spatial alignment to the paired IOS via a fixed case-specific similarity transformation $\mathcal{T}_c$. (b) Cross-sectional view of anatomically constrained matching: guided by 2D photo labels, a predicted gingival point rejects the closer tooth surface ($\otimes$) and matches to the nearest IOS gingival point (red arrow). (c) Adaptive matching, recomputing correspondences from updated predictions at each step.}
\label{fig:adaptive_surface_correspondence}
\end{figure}

Following synthetic training in Stage~I, the network can recover approximate 3D dental arch shapes from real photographs.
We align the resulting reconstruction with its paired IOS using similarity ICP~\cite{besl1992registration}, obtaining a case-specific similarity transformation $\mathcal{T}_c:\mathbb{R}^3\rightarrow\mathbb{R}^3$ that remains fixed during both mixed-domain adaptation stages (\cref{fig:adaptive_surface_correspondence}(a)).
Since spatial alignment alone does not establish pixel-to-surface correspondences, we match each predicted point to the nearest IOS surface point within the same annotated anatomical region (\cref{fig:adaptive_surface_correspondence}(b)).
As the network is trained on real data, these correspondences are recomputed from the updated point maps at each training step, rather than being fixed at the beginning of Stage~II (\cref{fig:adaptive_surface_correspondence}(c)).
For an anatomical class $k$, let $\mathcal{S}_k$ denote the corresponding IOS surface region.
At training step $t$, the correspondence for each $(s,\bm{u})\in\Omega_k$ is defined as

\begin{equation}
\bm{q}_{s,\bm{u}}^{(t)}
=
\underset{\bm{q}\in\mathcal{S}_k}
{\operatorname*{arg\,min}}
\left\|
\mathcal{T}_c\left(\bm{p}_{s,\bm{u}}^{(t)}\right) - \bm{q}
\right\|_2.
\label{eq:adaptive_correspondence}
\end{equation}
Correspondence search is performed without gradient propagation.
The resulting IOS points provide dynamic supervision through
\begin{equation}
\mathcal{L}_{\mathrm{point}}^{\mathrm{real}}
=
\frac{1}{|\Omega|}
\sum_{(s,\bm{u})\in\Omega}
\left\|
\mathcal{T}_c\left({\bm{p}}_{s,\bm{u}}^{(t)}\right) - \bm{q}_{s,\bm{u}}^{(t)}
\right\|_2.
\label{eq:real_point_loss}
\end{equation}

Combined with the 2D semantic supervision in \cref{eq:semantic_loss}, the real-data objective is defined as
\begin{equation}
\mathcal{L}_{\mathrm{global}}^{\mathrm{real}}
=
\mathcal{L}_{\mathrm{point}}^{\mathrm{real}}
+
\lambda_{\mathrm{sem}}^{\mathrm{real}}
\mathcal{L}_{\mathrm{sem}}.
\label{eq:real_base_loss}
\end{equation}
Stage~II jointly optimizes synthetic and real-data objectives:
\begin{equation}
\mathcal{J}_{\mathrm{global}}(\theta)
=
\eta\,\mathcal{L}_{\mathrm{global}}^{\mathrm{syn}}
+
(1-\eta)\,\mathcal{L}_{\mathrm{global}}^{\mathrm{real}}.
\label{eq:mixed_objectives}
\end{equation}
Here, $\theta$ denotes the global prediction network parameters, and $\eta\in(0,1)$ denotes the proportion of synthetic training batches, determining the effective weighting between the two domains.

\subsubsection{Local Enhancement Learning}
\label{subsubsec:surface_refinement_learning}

\textbf{Synthetic supervision.}
With the adapted global prediction network frozen, we train the local enhancement network to recover fine-scale occlusal geometry.
For synthetic data, pixel-aligned ground-truth point maps supervise 3D displacement refinement in both occlusal views:
\begin{equation}
\Delta\bm{p}_{s,\bm{u}}^{\mathrm{gt}}
=
\bm{p}_{s,\bm{u}}^{\mathrm{gt}} - \bm{p}_{s,\bm{u}}.
\label{eq:synthetic_displacement_target}
\end{equation}
With $\Delta\bm{p}_{s,\bm{u}}=\Delta\mathbf{P}_s(\bm{u})\in\mathbb{R}^3$ denoting the predicted 3D displacement at pixel $\bm{u}$ in occlusal view $s$, Stage~III optimizes the local enhancement network through the displacement regression loss
\begin{equation}
\mathcal{L}_{\mathrm{disp}}^{\mathrm{syn}}
=
\frac{1}{|\Omega_{\mathrm{occ}}|}
\sum_{(s,\bm{u})\in\Omega_{\mathrm{occ}}}
\left\|
\Delta\bm{p}_{s,\bm{u}} - \Delta\bm{p}_{s,\bm{u}}^{\mathrm{gt}}
\right\|_2.
\label{eq:synthetic_displacement_loss}
\end{equation}

\textbf{Mixed-domain adaptation.}
To adapt local enhancement to real intra-oral photographs, we extend PA-ASC to displacement supervision in Stage~IV.
Specifically, we establish correspondences on the displacement-refined geometry, leveraging the fine-scale representations learned in Stage~III.
With the global predictions fixed, the enhanced point $\tilde{\bm{p}}_{s,\bm{u}}^{(t)}=\widetilde{\mathbf{P}}_s^{(t)}(\bm{u})$ at training step $t$ is given by
\begin{equation}
\tilde{\bm{p}}_{s,\bm{u}}^{(t)}
=
\bm{p}_{s,\bm{u}} + \Delta\bm{p}_{s,\bm{u}}^{(t)}.
\label{eq:enhanced_point}
\end{equation}
Applying PA-ASC in \cref{eq:adaptive_correspondence} to these enhanced points yields the corresponding IOS surface points $\bm{q}_{s,\bm{u}}^{(t)}$.
In the IOS coordinate frame, the predicted and target displacements share the same starting point given by the aligned global prediction.
We therefore measure their discrepancy as:
\begin{equation}
\mathcal{L}_{\mathrm{disp}}^{\mathrm{real}}
=
\frac{1}{|\Omega_{\mathrm{occ}}|}
\sum_{(s,\bm{u})\in\Omega_{\mathrm{occ}}}
\left\|
\mathcal{T}_c\left(\tilde{\bm{p}}_{s,\bm{u}}^{(t)}\right) - {\bm{q}}_{s,\bm{u}}^{(t)}
\right\|_2.
\label{eq:real_displacement_loss}
\end{equation}

Stage~IV combines synthetic and real displacement supervision to adapt the local enhancement network:
\begin{equation}
\mathcal{J}_{\mathrm{local}}(\phi)
=
\eta\,\mathcal{L}_{\mathrm{disp}}^{\mathrm{syn}}
+
(1-\eta)\mathcal{L}_{\mathrm{disp}}^{\mathrm{real}}.
\label{eq:mixed_local_objectives}
\end{equation}
Here, $\phi$ denotes the local enhancement network parameters.

\section{Experiments}
\label{sec:experiments}

We evaluate reconstruction accuracy and efficiency, the contributions of the proposed components, and the utility of reconstructed geometry for downstream orthodontic analysis.

\subsection{Experimental Setup}
\label{subsec:experimental_setup}

\subsubsection{Datasets and Annotations}
\label{subsec:datasets}

\textbf{Synthetic data.}
We constructed a synthetic dataset from a private in-house collection of 10,934 independent cases, each containing colored IOS of both dental arches and adjacent gingiva with preserved inter-arch spatial relationships.
Five-view synthetic intra-oral images were rendered for each case.
The dataset was partitioned at the case level into 8,747 training, 1,093 validation, and 1,094 test cases (the Synthetic Test Set).

\textbf{Real data.}
We used the publicly available Bite2Text dataset released by the Oral and Dental Image aNalysis (ODIN) Challenge~\cite{lumetti2026bite2text,bolelli2026odin}.
The dataset comprises 1,000 patient cases collected from multiple clinical centers under diverse imaging protocols. Each case includes five-view intra-oral photographs, maxillary and mandibular IOS with preserved inter-arch spatial relationships, and a clinical report.
After excluding cases with incomplete photographs, IOS, or clinical reports,
987 cases were retained and partitioned at the patient level into 320 training, 67 validation, and 600 held-out test cases (the Real Test Set).

\textbf{Annotations.}
For both datasets, ToothInstanceNet~\cite{nistelrooij2025toothinstancenet} was used for tooth instance segmentation and FDI identification in the IOS, with non-tooth regions labeled as maxillary or mandibular gingiva.
The anatomical labels comprised 28 FDI tooth classes and two gingival classes ($K_{\mathrm{a}}=30$).
For synthetic data, Blender~\cite{blender2018} was used to render five-view RGB images together with pixel-aligned XYZ point maps and anatomical label maps.
For real data, SAM~3~\cite{carion2026sam3} was used for tooth and gingival segmentation in intra-oral photographs, while SegmentAnyTooth~\cite{nguyen2025segmentanytooth} provided FDI tooth identities.
These identities were assigned to the corresponding SAM~3 tooth regions based on mask overlap.

\begin{table*}[!t]
\caption{Quantitative reconstruction results on the Synthetic Test Set and the Real Test Set.}
\label{tab:main_comparison}
\centering
\fontsize{8.5}{9.5}\selectfont
\setlength{\tabcolsep}{1pt}
\renewcommand{\arraystretch}{1.11}

\makeatletter
\newcommand{\Tspan}[4]{%
\raisebox{\dimexpr-#1\ht\@arstrutbox/2-#1\dp\@arstrutbox/2-#2/2\relax}
[0pt][0pt]{\parbox[c]{#3}{#4}}}
\makeatother
\newcommand{\Tstat}[2]{%
\makebox[2.3em][r]{#1}\kern0.25pt$\pm$\kern0.25pt
\makebox[2.3em][r]{\mdseries #2}}
\newcommand{\Tbest}[2]{%
\makebox[2.3em][r]{\textbf{#1}}\kern0.25pt{\boldmath$\pm$}\kern0.25pt
\makebox[2.3em][r]{\textbf{#2}}}

\begin{tabular*}{\textwidth}{@{\extracolsep{\fill}}cllccccccc@{}}
\toprule
\Tspan{1}{0pt}{1.2cm}{\centering Dataset}
& \Tspan{1}{0pt}{1.1cm}{Surface}
& \Tspan{1}{0pt}{2.1cm}{Method}
& \multicolumn{2}{c}{Per-arch CD $\downarrow$}
& \multicolumn{5}{c@{}}{Joint (both arches)}\\
\cmidrule(lr){4-5}\cmidrule(l){6-10}
& & & Maxillary & Mandibular
& CD $\downarrow$ & Acc. $\downarrow$ & Cov. $\downarrow$
& HD95 $\downarrow$ & F@0.5 $\uparrow$\\
\midrule

\Tspan{7}{\dimexpr\aboverulesep+\belowrulesep+0.3pt+1pt\relax}
{1.2cm}{\centering Synthetic}
& \Tspan{4}{0pt}{1.1cm}{Teeth}
& VGGT
& \Tstat{0.681}{0.203} & \Tstat{0.567}{0.114}
& \Tstat{0.563}{0.099} & \Tstat{0.524}{0.110}
& \Tstat{0.603}{0.113} & \Tstat{1.826}{0.441}
& \Tstat{0.580}{0.088}\\
& & DA3
& \Tstat{0.965}{0.200} & \Tstat{0.911}{0.223}
& \Tstat{0.827}{0.155} & \Tstat{0.888}{0.187}
& \Tstat{0.767}{0.144} & \Tstat{2.380}{0.518}
& \Tstat{0.405}{0.071}\\
& & Parametric model
& \Tstat{1.362}{0.311} & \Tstat{1.220}{0.224}
& \Tstat{1.097}{0.199} & \Tstat{1.319}{0.328}
& \Tstat{0.876}{0.209} & \Tstat{3.896}{1.360}
& \Tstat{0.339}{0.053}\\
& & TeethDreamer
& \Tstat{1.211}{0.214} & \Tstat{1.198}{0.267}
& -- & -- & -- & -- & --\\
& & Ours
& \Tbest{0.247}{0.053} & \Tbest{0.306}{0.078}
& \Tbest{0.270}{0.057} & \Tbest{0.182}{0.031}
& \Tbest{0.358}{0.095} & \Tbest{1.424}{0.509}
& \Tbest{0.899}{0.037}\\
\noalign{\vskip0.5pt}
\cmidrule[0.3pt](lr){2-10}
\noalign{\vskip0.5pt}

& \Tspan{2}{0pt}{1.1cm}{Teeth +\\gingiva}
& VGGT
& \Tstat{0.720}{0.208} & \Tstat{0.681}{0.153}
& \Tstat{0.672}{0.143} & \Tstat{0.616}{0.137}
& \Tstat{0.727}{0.192} & \Tstat{2.306}{0.813}
& \Tstat{0.528}{0.091}\\
& & DA3
& \Tstat{1.139}{0.263} & \Tstat{1.010}{0.243}
& \Tstat{1.022}{0.214} & \Tstat{1.124}{0.229}
& \Tstat{0.919}{0.235} & \Tstat{3.148}{0.888}
& \Tstat{0.353}{0.064}\\
& & Ours
& \Tbest{0.300}{0.105} & \Tbest{0.415}{0.137}
& \Tbest{0.354}{0.112} & \Tbest{0.225}{0.035}
& \Tbest{0.483}{0.211} & \Tbest{2.034}{0.997}
& \Tbest{0.860}{0.046}\\
\midrule

\Tspan{7}{\dimexpr\aboverulesep+\belowrulesep+0.3pt+1pt\relax}
{1.2cm}{\centering Real}
& \Tspan{4}{0pt}{1.1cm}{Teeth}
& VGGT
& \Tstat{0.737}{0.301} & \Tstat{0.644}{0.206}
& \Tstat{0.637}{0.194} & \Tstat{0.631}{0.222}
& \Tstat{0.643}{0.211} & \Tstat{2.041}{1.181}
& \Tstat{0.537}{0.098}\\
& & DA3
& \Tstat{0.928}{0.605} & \Tstat{0.843}{0.560}
& \Tstat{0.784}{0.427} & \Tstat{0.807}{0.392}
& \Tstat{0.760}{0.475} & \Tstat{2.404}{1.345}
& \Tstat{0.469}{0.079}\\
& & Parametric model
& \Tstat{1.376}{0.395} & \Tstat{1.201}{0.264}
& \Tstat{1.108}{0.216} & \Tstat{1.261}{0.256}
& \Tstat{0.955}{0.242} & \Tstat{3.499}{0.940}
& \Tstat{0.328}{0.063}\\
& & TeethDreamer
& \Tstat{1.143}{0.181} & \Tstat{1.146}{0.286}
& -- & -- & -- & -- & --\\
& & Ours
& \Tbest{0.338}{0.163} & \Tbest{0.416}{0.171}
& \Tbest{0.350}{0.116} & \Tbest{0.272}{0.079}
& \Tbest{0.428}{0.184} & \Tbest{1.626}{1.132}
& \Tbest{0.831}{0.082}\\
\noalign{\vskip0.5pt}
\cmidrule[0.3pt](lr){2-10}
\noalign{\vskip0.5pt}

& \Tspan{2}{0pt}{1.1cm}{Teeth +\\gingiva}
& VGGT
& \Tstat{0.927}{0.360} & \Tstat{0.889}{0.259}
& \Tstat{0.872}{0.267} & \Tstat{0.696}{0.255}
& \Tstat{1.047}{0.344} & \Tbest{3.849}{1.554}
& \Tstat{0.484}{0.095}\\
& & DA3
& \Tstat{1.239}{0.758} & \Tstat{1.186}{0.554}
& \Tstat{1.113}{0.366} & \Tstat{0.992}{0.249}
& \Tstat{1.234}{0.529} & \Tstat{4.258}{1.669}
& \Tstat{0.396}{0.075}\\
& & Ours
& \Tbest{0.589}{0.259} & \Tbest{0.692}{0.242}
& \Tbest{0.618}{0.194} & \Tbest{0.349}{0.102}
& \Tbest{0.887}{0.340} & \Tstat{3.967}{1.648}
& \Tbest{0.719}{0.080}\\
\bottomrule
\end{tabular*}
\end{table*}

\subsubsection{Training and Implementation}
\label{subsec:implementation}

All input photographs were segmented using SAM~3 and resized and padded to $518\times518$.
Following VGGT, we adopt a backbone with 24 alternating-attention stages, a patch size of 14, and an embedding dimension of 1024. Multi-level features are extracted from stages 5, 12, 18, and 24.
Local enhancement operates at five spatial resolutions: $518\times518$, $259\times259$, $129\times129$, $64\times64$, and $32\times32$. 
The multi-view encoder and geometry decoder are initialized from pretrained VGGT, while the appearance encoder uses a pretrained VGG-16 network.

The global prediction network was trained for 30 epochs in Stage~I and 10 epochs in Stage~II.
The local enhancement network was subsequently trained for 16 epochs in Stage~III and 5 epochs in Stage~IV.
In both mixed-domain stages (Stages~II and~IV), each mini-batch contains either synthetic or real data, with a sampling ratio of 3:1 ($\eta=0.75$).
The semantic loss weights were set to $\lambda_{\mathrm{sem}}^{\mathrm{syn}}=\lambda_{\mathrm{sem}}^{\mathrm{real}}=0.05$, with class weights of 1 for each tooth class and 0.5 for each gingival class in both domains.

All stages used AdamW~\cite{loshchilov2019adamw} with a batch size of two.
Stage~I employed linear warmup from $10^{-8}$ to $5\times10^{-5}$ over the first 5\% of training, followed by cosine decay to $10^{-8}$.
Stages~II--IV used fixed learning rates of $5\times10^{-7}$, $10^{-4}$, and $2\times10^{-5}$, respectively.
All experiments were conducted on a single NVIDIA A100 80GB GPU.

\subsubsection{Comparison Methods}
\label{subsec:comparison_methods}

We compared Oral3R with four representative baselines spanning three categories:
\begin{itemize}
    \item \textbf{Feed-forward models.} VGGT~\cite{wang2025vggt}, the geometric backbone of Oral3R, serves as a direct point-map reconstruction baseline, while DA3~\cite{lin2026da3} employs a joint depth--ray representation.
    \item \textbf{Parametric model.} The parametric dental model~\cite{chen2024automatic} recovers tooth surfaces from intra-oral photographs using parametric tooth shape and arrangement priors.
    \item \textbf{Generative model.} TeethDreamer~\cite{xu2024teethdreamer} first generates novel views via diffusion and uses them to optimize NeuS~\cite{wang2021neus} for surface reconstruction. It reconstructs the maxillary and mandibular arches separately.
\end{itemize}
For a fair comparison, VGGT and DA3 were fine-tuned on the same synthetic and real training splits using Oral3R's two-stage training schedule.
Auxiliary semantic supervision and local occlusal enhancement were disabled. 
We used the same Poisson reconstruction procedure to convert predicted point clouds into surface meshes.
The parametric model and TeethDreamer were evaluated directly using their official implementations and pretrained weights.

\subsubsection{Evaluation Protocol}
\label{subsec:metrics}

\textbf{Evaluation surfaces.}
We evaluated tooth surfaces for all methods, and additionally evaluated complete dental surfaces (teeth and adjacent gingiva) for VGGT, DA3, and Oral3R.
For the tooth-only evaluation of these three methods, we used the anatomical labels of input photographs to distinguish tooth and gingival points in their predicted point maps before surface reconstruction.

\textbf{Evaluation alignment.}
We performed a separate alignment for evaluation.
This alignment was independent of the registration used to generate real-data training supervision.
VGGT, DA3, the parametric model, and Oral3R were aligned to the reference IOS using similarity ICP, with a single transformation per case shared by both arches.
For TeethDreamer, each arch was aligned independently.
To ensure a consistent anatomical basis for alignment across methods and reduce the influence of unobserved gingival regions, similarity transformations were estimated from tooth surfaces and applied unchanged to complete dental surface evaluation.

\textbf{Evaluation metrics.}
For both tooth-only and complete dental surface evaluation, we uniformly sampled 50,000 points per arch from the reconstructed and reference surfaces.
We evaluated bimaxillary point clouds using Chamfer distance (CD), accuracy (Acc.), coverage (Cov.), 95th-percentile Hausdorff distance (HD95), and surface F-score at 0.5~mm (F@0.5)~\cite{knapitsch2017tanks}.
CD is the mean of the prediction-to-reference (Acc.) and reference-to-prediction (Cov.) nearest-neighbor distances.
Maxillary and mandibular CD were additionally computed directly after joint alignment without separate arch-wise registration, whereas only per-arch tooth CD was reported for TeethDreamer.
All distances are reported in millimeters as patient-level mean $\pm$ standard deviation.

\begin{figure*}[!t]
\centering
\includegraphics[width=\textwidth,trim=0bp 12bp 0bp 15bp,clip]{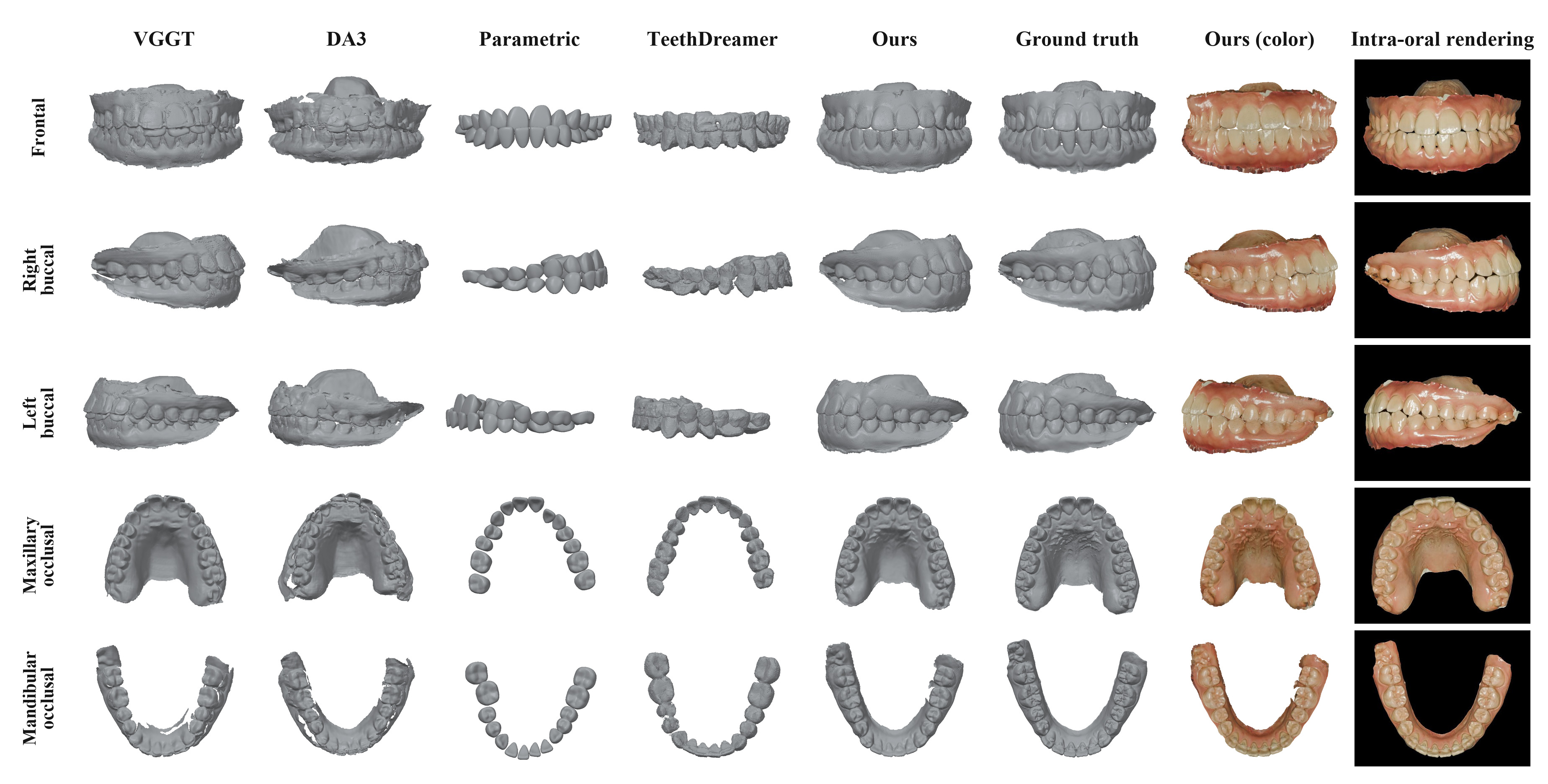}
\caption{Qualitative comparison of reconstruction methods on a representative case from the Synthetic Test Set. The Ours (color) column shows the reconstructed geometry with vertex colors derived from the input images. The independently reconstructed arches of TeethDreamer are combined using a shared transformation for visualization only.}
\label{fig:synthetic_comparison}
\end{figure*}

\begin{figure*}[!t]
\centering
\includegraphics[width=\textwidth,trim=0bp 12bp 0bp 15bp,clip]{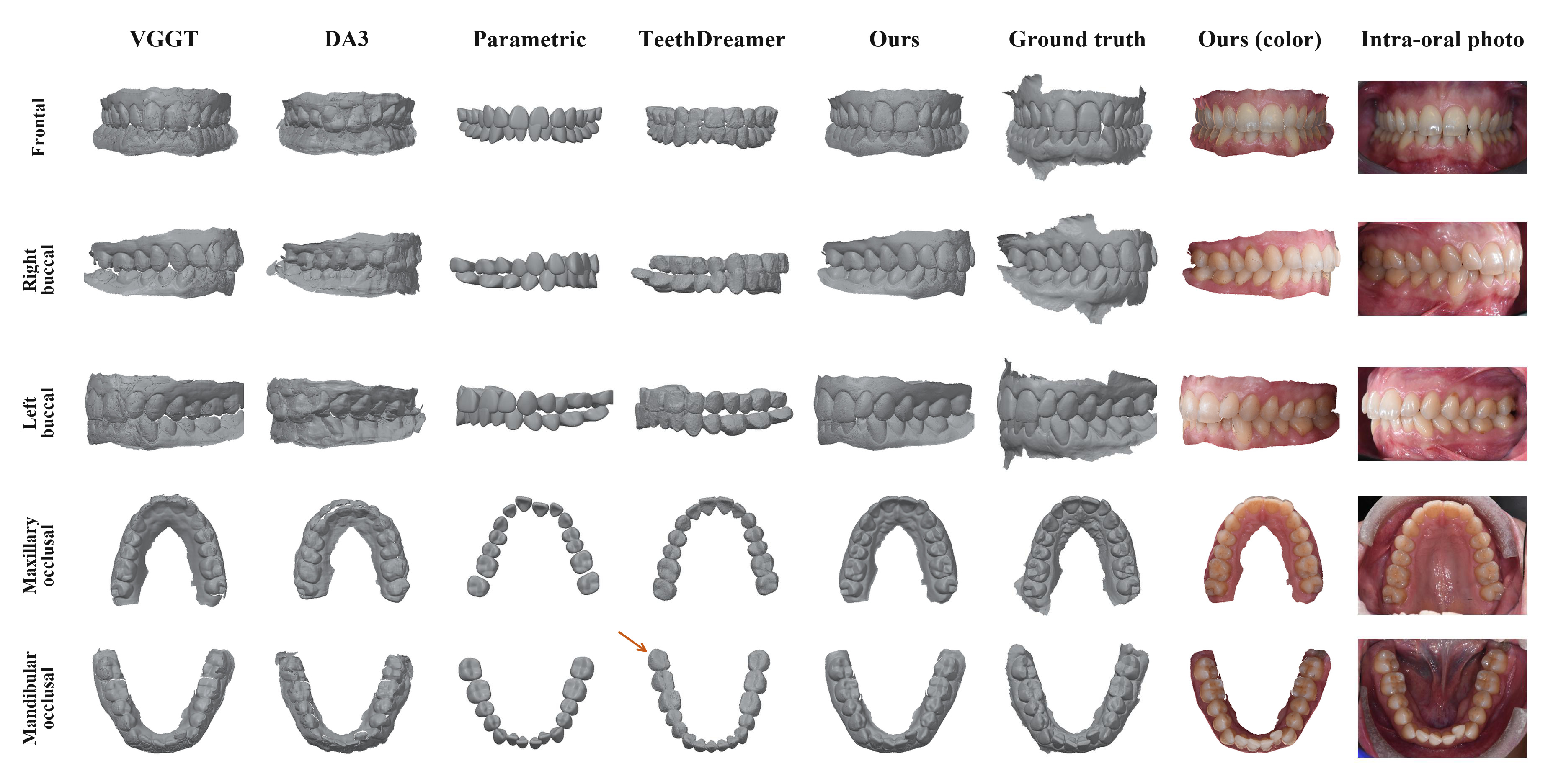}
\caption{Qualitative comparison of reconstruction methods on a representative case from the Real Test Set, following the same layout and visualization protocol as \protect\cref{fig:synthetic_comparison}. The orange arrow highlights an extra posterior tooth.}
\label{fig:reconstruction_comparison}
\end{figure*}

\subsection{Overall Reconstruction Results}
\label{subsec:overall_results}

\subsubsection{Quantitative Results}

\cref{tab:main_comparison} summarizes the quantitative comparisons on the Synthetic and Real Test Sets, where Oral3R achieves superior overall performance.
On the Synthetic Test Set, Oral3R achieves joint CD values of 0.270~mm for tooth surfaces and 0.354~mm for complete dental surfaces, substantially outperforming competing methods.
On the Real Test Set, it achieves corresponding CD values of 0.350~mm and 0.618~mm, reducing CD by 45.1\% and 29.1\% compared with VGGT, the strongest baseline, while improving tooth-surface F@0.5 from 0.537 to 0.831.
Together, these improvements indicate substantially better surface accuracy and completeness.
Oral3R also achieves lower CD for both arches under joint alignment, demonstrating its ability to preserve their relative spatial relationship.

\subsubsection{Qualitative Results}

\cref{fig:synthetic_comparison,fig:reconstruction_comparison} compare reconstruction results on representative cases from the Synthetic and Real Test Sets, respectively, illustrating both bimaxillary geometry and individual arch morphology.
As competing methods exhibit similar failure modes across both domains, we focus our detailed analysis on the clinical case in \cref{fig:reconstruction_comparison}.
VGGT and DA3 lack explicit tooth-identity semantic supervision, limiting their ability to recover anatomically consistent dental geometry across sparse views.
VGGT suffers from cross-view misalignment, pronounced surface layering, and oversmoothed occlusal fissures.
DA3 exhibits more severe geometric distortions, including fragmented tooth structures and irregular protrusions, potentially due to accumulated errors in depth and camera-ray predictions.
The parametric model and TeethDreamer produce anatomically plausible tooth shapes. 
However, they reconstruct tooth surfaces only and still exhibit deviations from patient-specific geometry.
The parametric model produces overly regular crown shapes and simplified occlusal surfaces, with tooth arrangements that poorly match the input observations. 
These limitations arise from its predefined statistical shape space and contour-based fitting.
TeethDreamer produces inaccurate tooth morphology and arrangement, including an extra posterior tooth absent from the reference IOS (as marked by the orange arrow in \cref{fig:reconstruction_comparison}). 
These inaccuracies arise because errors in the diffusion-generated images propagate into the final 3D reconstruction.
In contrast, Oral3R faithfully reconstructs the patient-specific dental arch morphology and inter-arch relationships observed in the reference IOS, while also recovering continuous adjacent gingival surfaces.
Its reconstructed crowns exhibit distinct cusps, ridges, and occlusal fissures that are largely absent or oversmoothed in competing methods.

\begin{figure}[!t]
\centering
\includegraphics[width=\columnwidth,trim=0bp 1bp 0bp 6bp,clip]{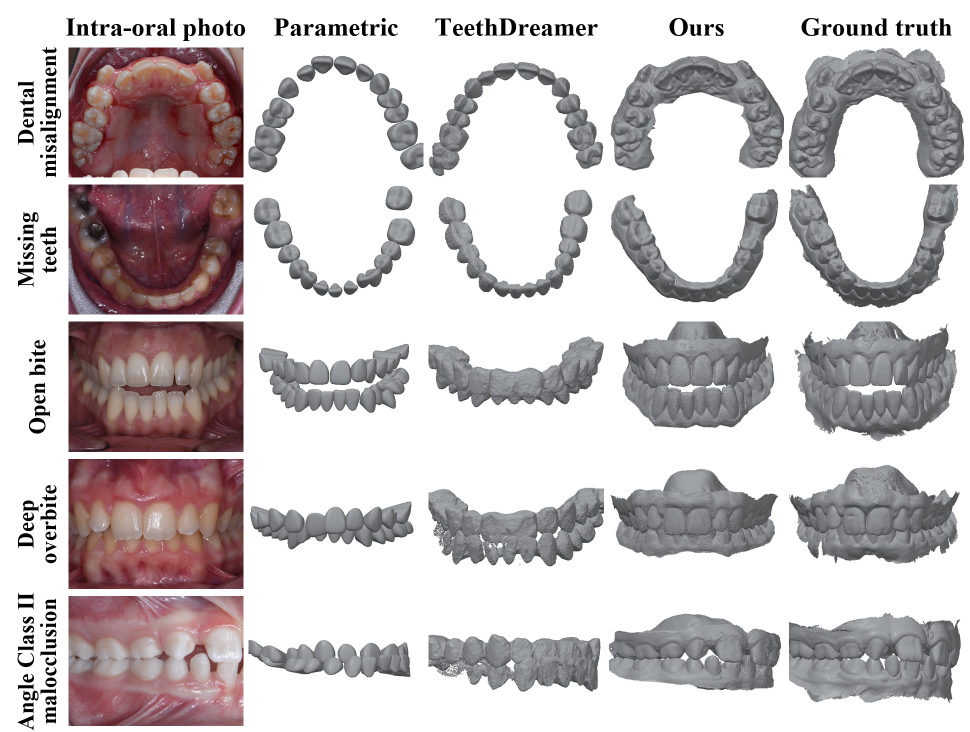}
\caption{Qualitative comparison of reconstruction methods across challenging dental conditions. TeethDreamer arches are combined for visualization as in \protect\cref{fig:synthetic_comparison}.}
\label{fig:complex_cases}
\end{figure}

\cref{fig:complex_cases} further compares Oral3R with the parametric model and TeethDreamer under challenging clinical conditions, focusing on patient-specific tooth arrangements and inter-arch relationships.
In the dental misalignment case, the parametric model partially captures anterior crowding but misplaces individual teeth, while TeethDreamer produces a more uniform alignment that fails to reflect the patient's actual crowding.
In the missing-tooth case, both methods reconstruct additional teeth within edentulous spaces.
In contrast, Oral3R preserves the irregular tooth arrangements and missing-tooth configurations observed in the reference IOS.
For different occlusal conditions, Oral3R reproduces the interincisal separation in the open-bite case and the pronounced anterior overlap in the deep-overbite case.
It also better preserves the relative positions of the canines and posterior teeth in the Angle Class II malocclusion case.
These results demonstrate the ability of Oral3R to recover patient-specific dentition and inter-arch relationships across diverse clinical conditions.

\subsubsection{Computational Efficiency}

\cref{tab:efficiency} compares the model parameters, peak GPU memory, and reconstruction time of different methods during inference with a batch size of one.
Total time (s) covers the entire reconstruction process, including 4.96~s of shared SAM~3 foreground segmentation for TeethDreamer and all feed-forward methods. Network forward-pass (Forward (s)) and mesh reconstruction (Poisson (s)) times are reported separately for feed-forward methods.
Compared with other feed-forward methods, Oral3R achieves higher reconstruction accuracy with similar model size, GPU memory requirements, and reconstruction time.
Both the parametric model and TeethDreamer require tens of minutes of patient-specific fitting for surface reconstruction.
Oral3R achieves 37.2$\times$ and 138.5$\times$ speedups over these methods, respectively.

\begin{table}[!t]
\caption{Computational efficiency comparison (batch size = 1).}
\label{tab:efficiency}
\centering
\fontsize{8}{9}\selectfont
\setlength{\tabcolsep}{3pt}
\renewcommand{\arraystretch}{1.05}
\begin{tabular*}{\columnwidth}{@{\extracolsep{\fill}}lccccc@{}}
\toprule
\textbf{Method}
& \textbf{\shortstack{Params.\\(M)}}
& \textbf{\shortstack{Peak GPU\\memory (GB)}}
& \textbf{\shortstack{Forward\\(s)}}
& \textbf{\shortstack{Poisson\\(s)}}
& \textbf{\shortstack{Total\\(s)}}\\
\midrule
Parametric    & 2.60    & 2.76 & \textemdash{} & \textemdash{} & 665.85\\
TeethDreamer  & 1464.26 & 7.83 & \textemdash{} & \textemdash{} & 2480.35\\
VGGT          & 941.77  & 8.06 & 0.26 & 12.50 & 17.72\\
DA3           & 1186.60 & 9.39 & 0.33 & 12.49 & 17.78\\
Ours    & 967.04  & 8.19 & 0.40 & 12.55 & 17.91\\
\bottomrule
\end{tabular*}
\end{table}

\begin{table*}[!t]
\caption{Ablation of semantic supervision, local occlusal enhancement, and real-data adaptation on tooth surfaces across the Synthetic and Real Test Sets.}
\label{tab:training_ablation}
\centering
\scriptsize
\setlength{\tabcolsep}{3.0pt}
\renewcommand{\arraystretch}{1.02}
\begin{tabular*}{\textwidth}{@{\extracolsep{\fill}}lcccccccc@{}}
\toprule
& \multicolumn{4}{c}{\textbf{Synthetic}}
& \multicolumn{4}{c}{\textbf{Real}}\\
\cmidrule(lr){2-5} \cmidrule(lr){6-9}
& \textbf{CD}$\downarrow$
& \textbf{HD95}$\downarrow$
& \textbf{F@0.5}$\uparrow$
& \textbf{Normal} ($^\circ$)$\downarrow$
& \textbf{CD}$\downarrow$
& \textbf{HD95}$\downarrow$
& \textbf{F@0.5}$\uparrow$
& \textbf{Normal} ($^\circ$)$\downarrow$\\
\midrule

\multicolumn{9}{@{}l}{\textbf{(a) Semantic Supervision}}\\
w/o Semantic Loss
& \metricstat{0.527}{0.099}
& \metricstat{1.580}{0.399}
& \metricstat{0.603}{0.091}
& \metricstat{27.13}{4.60}
& \metricstat{0.563}{0.271}
& \metricstat{1.880}{1.273}
& \metricstat{0.612}{0.119}
& \metricstat{29.93}{7.12}\\

\addlinespace[2pt]
\multicolumn{9}{@{}l}{\textbf{(b) Local Occlusal Enhancement}}\\
w/o Enhancement
& \metricstat{0.297}{0.055}
& \metricstat{1.445}{0.503}
& \metricstat{0.883}{0.037}
& \metricstat{17.77}{1.91}
& \metricstat{0.371}{0.119}
& \metricstat{1.732}{1.129}
& \metricstat{0.813}{0.080}
& \metricstat{21.94}{3.01}\\

\addlinespace[2pt]
\multicolumn{9}{@{}l}{\textbf{(c) Effectiveness of Real-Data Adaptation}}\\
Synthetic Only
& {\bfseries\boldmath\metricstat{0.266}{0.057}}
& {\bfseries\boldmath\metricstat{1.396}{0.514}}
& {\bfseries\boldmath\metricstat{0.903}{0.037}}
& \metricstat{13.41}{1.84}
& \metricstat{0.619}{0.290}
& \metricstat{2.053}{1.861}
& \metricstat{0.558}{0.103}
& \metricstat{34.65}{5.59}\\

\addlinespace[2pt]
\textbf{Full Model}
& \metricstat{0.270}{0.057}
& \metricstat{1.424}{0.509}
& \metricstat{0.899}{0.037}
& {\bfseries\boldmath\metricstat{13.33}{1.81}}
& {\bfseries\boldmath\metricstat{0.350}{0.116}}
& {\bfseries\boldmath\metricstat{1.626}{1.132}}
& {\bfseries\boldmath\metricstat{0.831}{0.082}}
& {\bfseries\boldmath\metricstat{18.70}{2.90}}\\
\bottomrule
\end{tabular*}
\end{table*}

\begin{figure*}[!t]
\centering
\includegraphics[width=\textwidth]{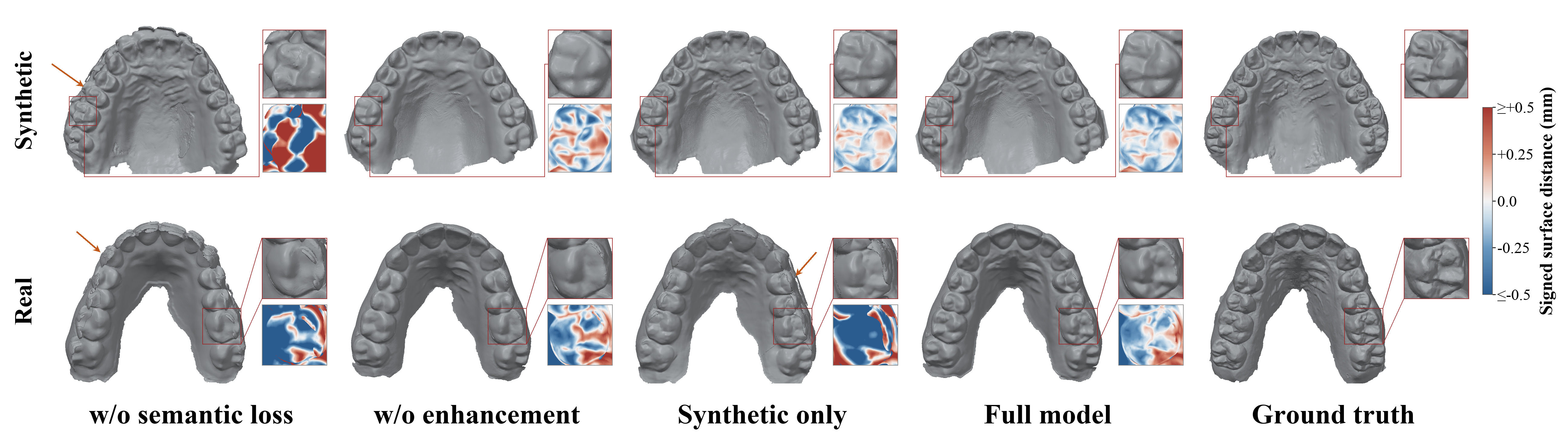}
\caption{Qualitative ablation results of Oral3R on the Synthetic and Real Test Sets. Reconstructed surfaces are compared with the reference IOS, with enlarged molar regions (top insets) and corresponding signed surface distance error maps (bottom insets) highlighting differences in local crown morphology. Orange arrows indicate surface layering artifacts.}
\label{fig:residual_ablation}
\end{figure*}

\normalcolor
\subsection{Ablation Studies}
\label{subsec:component_analysis}

We conduct ablation studies to assess the contributions of semantic supervision, local occlusal enhancement, and real-data adaptation to reconstruction quality.
\cref{tab:training_ablation} summarizes the quantitative results. 
We also report the mean unsigned angular error between predicted and reference occlusal surface normals.
\cref{fig:residual_ablation} shows representative reconstructions on synthetic (top) and real (bottom) data.
Enlarged molar views and signed surface-distance maps highlight local crown morphology and reconstruction errors.

\subsubsection{Semantic Supervision}
\label{subsec:ablation_anatomy}

We first examine the influence of auxiliary semantic supervision by removing the semantic loss in Stages~I and~II.
As shown in \cref{tab:training_ablation}, reconstruction performance deteriorates across all metrics on both test sets.
Pronounced surface layering is observed along the dental arches in both cases (orange arrows in \cref{fig:residual_ablation}).
In the synthetic case, the reconstructed arch also becomes visibly narrower than the reference IOS, failing to preserve the patient's wide arch proportions.
Without semantic supervision, point-map regression alone lacks explicit tooth-identity cues, leading to cross-view misalignment in the reconstruction results.

\subsubsection{Local Occlusal Enhancement}
\label{subsec:ablation_architecture}

We further ablate the local enhancement network by removing it and evaluating the global predictions alone.
As shown in \cref{fig:residual_ablation}, removing local enhancement leads to oversmoothed occlusal ridges and fissures, with noticeable residual errors around cusps and grooves in the signed distance maps.
Enabling local enhancement recovers sharper cusp contours and finer fissure patterns, reducing local errors in both synthetic and real cases.
These qualitative improvements are also reflected in consistent gains across all metrics on both test sets, particularly in surface normal accuracy (\cref{tab:training_ablation}).
Patch-based tokenization in the global backbone may limit the recovery of spatial details. 
The local enhancement network complements global geometric features with fine-grained RGB cues to refine crown details.

\subsubsection{Effectiveness of Real-Data Adaptation}
\label{subsec:ablation_adaptation}

We assess the contribution of mixed-domain adaptation by omitting Stages~II and~IV, and training both networks exclusively on synthetic data.
As shown in \cref{fig:residual_ablation}, the synthetic-only model recovers detailed occlusal morphology with small surface error in the synthetic case.
However, when applied to clinical photographs, the synthetic-only model produces pronounced surface layering (orange arrows in \cref{fig:residual_ablation}), irregular crown contours, and oversmoothed occlusal fissures.
The molar error maps also reveal substantial systematic surface deviations.
These artifacts can be attributed to the appearance gap between synthetic and real data.
In contrast, the full model achieves substantial improvements across all metrics on the Real Test Set while maintaining comparable performance on the Synthetic Test Set (\cref{tab:training_ablation}).
These results demonstrate the effectiveness of dual-domain geometry learning in bridging the synthetic-to-real domain gap.

\subsection{Downstream Orthodontic Analysis}
\label{subsec:orthodontic_analysis}

To assess downstream clinical utility, we performed six orthodontic classification tasks derived from ODIN Bite2Text clinical reports: overbite, right and left molar relationships, right and left canine relationships, and dental midline alignment.
Using patient-level five-fold cross-validation on the 600-case Real Test Set, we trained a Point Transformer V3 classifier~\cite{wu2024ptv3} on reference IOS and tested it on both reference IOS and point clouds reconstructed by Oral3R.
A DINOv3 classifier~\cite{simeoni2025dinov3} trained on the five input photographs served as the image-only baseline.

As shown in \cref{tab:clinical_results}, Oral3R outperforms the image-only baseline on five of the six tasks and achieves comparable performance on overbite.
The mean macro-F1 improves from 0.508 to 0.606, approaching the 0.661 achieved using reference IOS.
Improvements are most pronounced for molar and canine relationships, with modest gains in dental midline alignment.
These results confirm that explicit 3D geometry recovered from routine photographs preserves key spatial cues for orthodontic assessment.

\begin{table}[!t]
\caption{Orthodontic classification performance (macro-F1, fold-wise mean $\pm$ SD).}
\label{tab:clinical_results}
\centering
\footnotesize
\setlength{\tabcolsep}{3pt}
\renewcommand{\arraystretch}{1.0}
\begin{tabular*}{\columnwidth}{@{\extracolsep{\fill}}lrrr@{}}
\toprule
\textbf{Task} & \textbf{Ref. IOS} & \textbf{Recon.} & \textbf{Images}\\
\midrule
Overbite & $0.722\pm0.060$ & $0.619\pm0.050$ & $0.623\pm0.033$\\
Molar rel. (right) & $0.681\pm0.065$ & $0.621\pm0.059$ & $0.491\pm0.041$\\
Molar rel. (left) & $0.675\pm0.087$ & $0.609\pm0.096$ & $0.452\pm0.013$\\
Canine rel. (right) & $0.660\pm0.051$ & $0.618\pm0.064$ & $0.503\pm0.049$\\
Canine rel. (left) & $0.676\pm0.083$ & $0.614\pm0.041$ & $0.472\pm0.035$\\
Midline alignment & $0.551\pm0.088$ & $0.558\pm0.066$ & $0.509\pm0.060$\\
\midrule
Mean & $0.661\pm0.055$ & $0.606\pm0.051$ & $0.508\pm0.015$\\
\bottomrule
\end{tabular*}
\end{table}

\section{Discussion}
\label{sec:discussion}

Oral3R is the first feed-forward framework for 3D dental surface reconstruction from five intra-oral photographs, achieving high-quality reconstruction efficiently.
Despite these promising results, our work has several limitations that motivate future research.
\begin{itemize}
    \item \textbf{Broader clinical generalizability.} Our real-data adaptation and evaluation rely on a single public dataset, which may not fully capture variations in imaging devices, acquisition protocols, and patient populations across clinical settings. 
    Future work will collect more diverse clinical data from additional centers and validate the framework on independent external cohorts.
    \item \textbf{Clinical and longitudinal evaluation.} Current validation relies primarily on geometric metrics and downstream orthodontic classification, without direct clinician assessment or longitudinal tracking. 
    Future studies will involve orthodontists to evaluate whether reconstructed 3D geometry improves clinical assessment accuracy, 
    alongside longitudinal studies for treatment progress tracking and remote orthodontic monitoring.
    \item \textbf{Extension to endoscopic videos.} Oral3R currently operates on five routine intra-oral photographs. 
    Extending Oral3R to intra-oral endoscopic videos could enable 3D surface reconstruction during clinical procedures, providing spatial anatomical information for clinical documentation and education.
\end{itemize}

\section{Conclusion}
\label{sec:conclusion}

\looseness=-1
We presented Oral3R, a feed-forward framework for reconstructing the 3D geometry of both dental arches and adjacent gingiva from five routine intra-oral photographs without known camera parameters. 
The hierarchical reconstruction architecture combines global structure prediction and local occlusal enhancement to recover coherent dental arch structures and detailed crown morphology.
Progressive dual-domain geometry learning enables effective adaptation to real clinical photographs.
Extensive experiments demonstrate superior reconstruction performance over existing methods. The reconstructed geometry also preserves key anatomical information for downstream orthodontic analysis.
Oral3R provides an efficient approach to high-fidelity 3D dental reconstruction from routine intra-oral photographs.

\bibliographystyle{IEEEtran}
\bibliography{references}

\end{document}